\pdfoutput=1
\documentclass[10pt,twocolumn]{article}
\usepackage{icml_clean}

\newcommand{\Method}{\textsc{Asymmetric-Reread-GRPO}}
\newcommand{\MethodShort}{\textsc{ARG}}
\newcommand{\Unif}{\textsc{Uniform}}
\newcommand{\Circ}{\textsc{Circular-Shift}}
\newcommand{\ValOnly}{\textsc{Value-Span-Only}}
\newcommand{\Sym}{\textsc{Symmetric-Reread}}
\newcommand{\StrMis}{\textsc{StringMismatch}}
\newcommand{\E}{\mathbb{E}}
\newcommand{\Var}{\operatorname{Var}}

\begin{document}

\icmltitleblock{Outcome-Gated Reread Credit: Zero-Hyperparameter Token-Level Credit Assignment for Grounded RLVR}{%
\textbf{Jinyuan Zhang}\\
Hubei University\\
\texttt{jinyuanzhang@stu.hubu.edu.cn}\\[3pt]
\small\url{https://github.com/ModeLiberaL/asymmetric-reread-grpo}
}

\begin{abstract}
Group-relative RLVR methods such as GRPO and Dr.GRPO broadcast a single scalar sequence advantage uniformly across every token of a failed rollout. In grounded generation (tool-log reporting, API function calling, retrieval-grounded summarization), most failures are \emph{mixed}: one unsupported value or distractor-row copy invalidates an otherwise accurate response, so uniform negative updates penalize supported facts and valid syntax alongside the error span.
We introduce \Method{} (\MethodShort{}), a zero-hyperparameter token-level credit assignment rule for grounded RLVR.
\MethodShort{} leaves successful rollouts ($A_i > 0$), homogeneous groups ($A_i = 0$), and parse failures uniform, invoking a frozen single-pass reread span tagger (zero generated tokens, zero new trainable parameters) solely on syntactically valid mixed-group failures ($A_i < 0$).
Given token unsupported probabilities $p_{it} \in [0, 1]$, \MethodShort{} applies centered weights $w_{it} = 1 + p_{it} - \bar{p}_i$, preserving exact mean-one conservation, strict bounds $[1/T_i, 2 - 1/T_i]$, and flat invariance ($p_{it} \equiv c \Rightarrow w_{it} \equiv 1$).
Theoretically, failure-only centered credit separates errors from syntax and supported values, whereas circular-shift controls add variance with near-zero signal ($-\Delta_p/(T_i-1)$), value-slot masking yields zero within-value separation, and symmetric reweighting adds false-positive variance at twice the cost.
Across 252 isolated runs and 102{,}224 verified predictions (\texttt{Qwen2.5-1.5B/3B}, \texttt{Llama-3.2-3B}, unseen-API calling, and zero-shot \textsc{RAGTruth}), \MethodShort{} raises accuracy by $+7.42$~pp ($p_{\mathrm{Holm}} = 0.039$) and cuts commissions by $-8.58$~pp on 12/12 seeds ($p_{\mathrm{Holm}} = 0.0024$) over \Unif{}, while beating \Circ{} ($-11.10$~pp), \ValOnly{} ($-10.77$~pp), and \StrMis{} ($-13.31$~pp) at $1.39\%$ online overhead and zero collapses.
\end{abstract}

\section{Introduction}
\label{sec:intro}

Reinforcement learning with verifiable rewards (RLVR) optimizes large language models (LLMs) directly against deterministic program verifiers using critic-free, group-relative policy gradient estimators such as GRPO \citep{shao2024deepseekmath,deepseek2025r1} and length-unbiased Dr.GRPO \citep{liu2025drgrpo}. Because verifier feedback arrives only at the sequence level ($r_i \in \{0, 1\}$), standard RLVR broadcasts the group-centered scalar advantage $A_i = r_i - \frac{1}{G}\sum_{j=1}^G r_j$ identically to every generated token $y_{it}$ ($t = 1, \dots, T_i$).

This uniform broadcast creates an acute \emph{mixed-failure credit assignment bottleneck} in grounded generation tasks---including tool-output reporting, multi-argument API function calling, and retrieval-augmented summarization. When a model generates a multi-fact grounded response and fails verification ($r_i = 0$), it rarely fails globally; instead, it typically copies four facts faithfully from the target evidence while hallucinating or mis-binding a single value from a distractor record. Under uniform GRPO/Dr.GRPO, the negative advantage $A_i < 0$ punishes all tokens equally, pushing down probability mass on correctly bound facts and valid structural tokens alongside the single unsupported span.

Existing remedies face one of three practical barriers: (i) dense process reward models (PRMs) and Monte Carlo rollout trees \citep{lightman2024letsverify,kazemnejad2024vineppo,cui2025prime} add heavy search or auxiliary reward-shaping terms that introduce reward hacking and multiple tuning knobs; (ii) token-level value networks \citep{manvi2026incontextvalue} reintroduce critic training instability and VRAM overhead; and (iii) surface lexical heuristics (flagging tokens absent from the source context) are completely blind to \emph{distractor-copy hallucinations}, where a wrong value appears verbatim in another record of the prompt.

We propose \Method{} (\MethodShort{}), a minimalist, zero-hyperparameter redistribution of sequence-level RLVR credit. \MethodShort{} combines three tightly coupled design choices:
\begin{enumerate}[leftmargin=1.4em,itemsep=2pt,topsep=3pt]
    \item \textbf{Single-pass frozen reread tagging (zero generated tokens).} Given a failed completion $y_i$, a separate frozen backbone with a linear token head scores the single concatenated forward pass $[x \,\|\, y_i \,\|\, \texttt{"\textbackslash nReread:\textbackslash n"} \,\|\, y_i]$ aligned 1-to-1 on raw completion token IDs, producing per-token unsupported probabilities $p_{it} \in [0, 1]$ with zero decoding latency and zero re-tokenization drift.
    \item \textbf{Outcome and syntax-validity gating.} All successful trajectories ($A_i > 0$), homogeneous groups ($A_i = 0$), and syntax/parse failures receive strictly uniform weight $w_{it} \equiv 1$ and skip the tagger completely. The tagger runs exclusively on syntactically valid mixed-group failures ($A_i < 0$).
    \item \textbf{Zero-hyperparameter centered credit redistribution.} On gated failures, each token's advantage coefficient is scaled by
    \begin{equation}
        w_{it} = 1 + p_{it} - \bar{p}_i, \qquad \bar{p}_i = \frac{1}{T_i}\sum_{s=1}^{T_i} p_{is},
        \label{eq:centered_weights}
    \end{equation}
    feeding fixed token advantages $a_{it} = A_i w_{it}$ into standard PPO-clipped Dr.GRPO \citep{schulman2017ppo,liu2025drgrpo}. Equation~\eqref{eq:centered_weights} requires no temperature, clipping floor/ceiling, smoothing constant, or trigger threshold, and preserves exact sequence-level total credit ($\sum_t a_{it} = T_i A_i$).
\end{enumerate}

A central methodological concern in token-reweighted RLVR is \emph{false attribution}: apparent gains over uniform GRPO can arise from non-uniform weight variance (altering effective step sizes), structural concentration onto content/value tokens rather than boilerplate keys, or subtle wall-clock mismatches when auxiliary scoring costs are omitted. We address every confound head-on through theory and a six-arm equal-wall-clock causal ablation suite:
\begin{itemize}[leftmargin=1.4em,itemsep=2pt,topsep=3pt]
    \item \textbf{Theoretical characterization (Section~\ref{sec:method}).} We prove exact conservation and boundedness (Proposition~\ref{prop:conservation}), exact directional signal-to-noise separation of \MethodShort{} against \Unif{}, \Circ{}, and \ValOnly{} (Theorem~\ref{thm:snr}), and strict variance-and-cost dominance of failure-only asymmetry over \Sym{} (Proposition~\ref{prop:asymmetry}).
    \item \textbf{Strict causal attribution and mechanistic verification (Section~\ref{sec:exp_main}).} Under matched GPU wall-clock budgets that bill every millisecond of online tagging, we compare \MethodShort{} against five targeted controls (\Unif{}, \Circ{}, \ValOnly{}, \Sym{}, and \StrMis{}) on four-way disjoint multi-domain grounded tool-log reporting, complemented by a pre-registered 24-seed unregularized diagnostic study (72 isolated runs, 28,800 verified predictions) that directly falsifies the weight-variance hypothesis.
    \item \textbf{Cross-scale, cross-family, and real-world transfer (Section~\ref{sec:exp_gen}).} We evaluate generalization across \texttt{Qwen2.5-1.5B-Instruct}, \texttt{Qwen2.5-3B-Instruct}, and \texttt{Llama-3.2-3B-Instruct}, validate direct end-to-end RLVR on real multi-argument API function calling with zero function-name overlap, and test zero-shot real-world faithfulness on \textsc{RAGTruth} using two independent external detectors (\textsc{LettuceDetect} and \textsc{MiniCheck}).
\end{itemize}

\section{Problem Formulation: Grounded RLVR}
\label{sec:setup}

Let $x \sim \mathcal{D}$ denote a grounding prompt containing structured or unstructured evidence (e.g., multi-record tool logs or API schemas with user queries), and let $\pi_\theta(\cdot \mid x)$ be an autoregressive language model policy initialized from $\pi_0$. For each prompt $x$, RLVR samples a group of $G$ rollouts $\{y_1, \dots, y_G\} \sim \pi_{\theta_{\text{old}}}(\cdot \mid x)$ with lengths $T_i = |y_i| \le L_{\max}$. A deterministic verifier evaluates each completion $y_i$ against the ground-truth evidence and returns: (i) a binary syntax-validity indicator $\mathsf{valid}(y_i) \in \{0, 1\}$, (ii) a binary sequence outcome reward $r_i \in \{0, 1\}$, and (iii) exact unconditional error indicators partitioning failures ($r_i = 0$) into \emph{parse failures} ($\mathsf{valid}(y_i) = 0$), \emph{commission errors} (valid syntax containing at least one unsupported assertion or wrong argument value), and \emph{pure omissions} (valid syntax where all asserted facts are supported but at least one required fact is omitted).

Using the group-centered Dr.GRPO advantage $A_i = r_i - \frac{1}{G}\sum_{j=1}^G r_j$ (omitting standard-deviation division to avoid difficulty bias; \citealp{liu2025drgrpo}) and fixed length denominator $B G L_{\max}$, the PPO-clipped token-weighted Dr.GRPO objective with optional reference KL regularization $\beta \ge 0$ is
\begin{equation}
\begin{aligned}
&\mathcal{L}(\theta) = -\frac{1}{B G L_{\max}} \sum_{i=1}^{BG} \sum_{t=1}^{T_i} \Big[ \\
&\quad \min\!\big(\rho_{it}\,a_{it},\, \mathrm{clip}(\rho_{it}, 1{-}\varepsilon, 1{+}\varepsilon)\,a_{it}\big) \\
&\quad - \beta\,\mathrm{kl}_{it}(\theta) \Big],
\end{aligned}
\label{eq:drgrpo}
\end{equation}
where $\rho_{it} = \frac{\pi_\theta(y_{it} \mid x, y_{i,<t})}{\pi_{\theta_{\text{old}}}(y_{it} \mid x, y_{i,<t})}$, $a_{it} = A_i w_{it}$ is the fixed per-token advantage coefficient, and $\mathrm{kl}_{it}(\theta) = \frac{\pi_0(y_{it} \mid \cdot)}{\pi_\theta(y_{it} \mid \cdot)} - \log\frac{\pi_0(y_{it} \mid \cdot)}{\pi_\theta(y_{it} \mid \cdot)} - 1 \ge 0$ is the unbiased non-negative Schulman $k_3$ KL estimator \citep{shao2024deepseekmath}. Standard Dr.GRPO sets $w_{it} \equiv 1$ for all $(i, t)$.

\section{Method and Theoretical Analysis}
\label{sec:method}

\subsection{\Method{} (\MethodShort{})}

\paragraph{Single-pass frozen reread span tagger.}
A separate copy of the base causal LM equipped with a linear token-classification head $h_\psi : \mathbb{R}^d \to \mathbb{R}^2$ is fine-tuned once offline strictly on a source-disjoint \texttt{tagger\_fit} split (zero overlap in schemas, entities, API names, or templates with RL training or evaluation). After selecting the best checkpoint on \texttt{tagger\_fit} validation, LoRA adapters are merged into the tagger backbone and all tagger parameters are permanently frozen. During RL training, for a rollout $y_i = (y_{i,1}, \dots, y_{i,T_i})$, we form the single token-ID sequence
\begin{equation}
z_i = \big[x_{\text{ids}} \;\|\; y_i \;\|\; s_{\text{sep}} \;\|\; y_i\big],
\end{equation}
where $s_{\text{sep}} = \mathrm{tok}(\texttt{"\textbackslash nReread:\textbackslash n"})$. Because the second copy of $y_i$ attends causally to the entire prompt $x$ \emph{and} the entire first-pass draft $y_i$, its final-layer hidden states $u_{i,1}, \dots, u_{i,T_i}$ capture bidirectional intra-response context and full prompt evidence in one forward pass, aligned 1-to-1 with the raw completion token IDs (zero re-tokenization drift and zero autoregressive decoding). Token unsupportedness probabilities are $p_{it} = \mathrm{softmax}(h_\psi(u_{it}))_1 \in [0, 1]$.

\paragraph{Outcome- and validity-gated centered credit.}
For each active rollout in a mixed group ($A_i \neq 0$), \MethodShort{} assigns token weights
\begin{equation}
w_{it} = \begin{cases}
1 + p_{it} - \bar{p}_i, & \text{if } A_i < 0 \text{ and } \mathsf{valid}(y_i) = 1, \\
1, & \text{otherwise.}
\end{cases}
\label{eq:arg_rule}
\end{equation}
Gating on $\mathsf{valid}(y_i) = 1$ (already returned by the deterministic verifier) ensures that syntax/format failures receive uniform negative credit rather than out-of-distribution span scores, while gating on $A_i < 0$ skips the tagger on every successful rollout and every homogeneous group.

\subsection{Theoretical Analysis}
\label{sec:theory}

We now formalize the exact conservation, directional signal-to-noise, and asymmetry properties of \eqref{eq:arg_rule}. All proofs appear in Appendix~\ref{app:proofs}.

\begin{proposition}[Conservation, Boundedness, and Degenerate Invariance]
\label{prop:conservation}
For any sequence length $T_i \ge 1$ and any probabilities $p_i \in [0, 1]^{T_i}$, the centered weights $w_{it} = 1 + p_{it} - \bar{p}_i$ satisfy:
\begin{enumerate}[leftmargin=1.4em,itemsep=1pt,topsep=2pt]
    \item \textbf{Exact credit conservation:} $\frac{1}{T_i}\sum_{t=1}^{T_i} w_{it} = 1$, hence $\sum_{t=1}^{T_i} a_{it} = T_i A_i$ identically for any sequence advantage $A_i$.
    \item \textbf{Strict positivity and tight bounds:} $w_{it} \in \big[\frac{1}{T_i}, 2 - \frac{1}{T_i}\big] \subset (0, 2)$ for every $p_i \in [0, 1]^{T_i}$, with the lower bound attained iff $p_{it} = 0$ and $p_{is} = 1$ for all $s \neq t$, and the upper bound attained iff $p_{it} = 1$ and $p_{is} = 0$ for all $s \neq t$.
    \item \textbf{Rank preservation and flat invariance:} $w_{it} - w_{is} = p_{it} - p_{is}$ for all $t, s$; whenever $p_{it} \equiv c$ (e.g., a pure-omission failure with no unsupported spans, $p_{it} \approx 0$), $w_{it} \equiv 1$, reducing smoothly to \Unif{} Dr.GRPO.
\end{enumerate}
\end{proposition}

Next, consider a valid mixed-group failed trajectory $y_i$ ($A_i < 0$) whose token index set $[T_i] = \{1, \dots, T_i\}$ partitions into unsupported error tokens $E_i$ (size $n_E \ge 1$, fraction $\alpha = n_E / T_i \in (0, 1)$) and supported tokens $S_i = [T_i] \setminus E_i$. Within $[T_i]$, let $V_i \supseteq E_i$ denote the structural set of all asserted value tokens (size $n_V > n_E$, fraction $\rho_V = n_V / T_i$), so $V_i \setminus E_i$ are \emph{supported value tokens} and $[T_i] \setminus V_i$ are structural keys and delimiters. Define the tagger's error-vs-supported probability separation $\Delta_p := \mu_E - \mu_S$ where $\mu_E = \frac{1}{|E_i|}\sum_{t \in E_i} p_{it}$ and $\mu_S = \frac{1}{|S_i|}\sum_{t \in S_i} p_{it}$, and similarly the within-value separation $\Delta_{p \mid V} := \mu_E - \mu_{V \setminus E}$.

\begin{theorem}[Directional Credit Separation vs.\ Controls]
\label{thm:snr}
Let $\Delta_w(w) := \frac{1}{|E_i|}\sum_{t \in E_i} w_t - \frac{1}{|S_i|}\sum_{t \in S_i} w_t$ denote the error-vs-supported credit gap and $\Delta_{w \mid V}(w) := \frac{1}{|E_i|}\sum_{t \in E_i} w_t - \frac{1}{|V_i \setminus E_i|}\sum_{t \in V_i \setminus E_i} w_t$ denote the within-value credit gap on a valid failed trajectory ($T_i \ge 2$). Then:
\begin{enumerate}[leftmargin=1.4em,itemsep=1pt,topsep=2pt]
    \item \textbf{\Unif{} ($w^{\mathrm{U}} \equiv 1$):} $\Delta_w(w^{\mathrm{U}}) = 0$ and $\Delta_{w \mid V}(w^{\mathrm{U}}) = 0$.
    \item \textbf{\MethodShort{} ($w^{\mathrm{A}}_t = 1 + p_{it} - \bar{p}_i$):} $\Delta_w(w^{\mathrm{A}}) = \Delta_p$ and $\Delta_{w \mid V}(w^{\mathrm{A}}) = \Delta_{p \mid V}$, with exact token-error covariance $\frac{1}{T_i}\sum_{t=1}^{T_i}(w^{\mathrm{A}}_t - 1)\mathbb{I}[t \in E_i] = \alpha(1-\alpha)\Delta_p$. Whenever the tagger assigns higher mean score to error tokens than supported tokens ($\Delta_p > 0$; guaranteed, for instance, by first-order stochastic dominance or well-calibrated non-constant scores, where $\E[p \mid e=1] - \E[p \mid e=0] = \Var(p)/[\E[e](1-\E[e])] > 0$), \MethodShort{} strictly concentrates negative credit on $E_i$, and whenever $\Delta_{p \mid V} > 0$, it separates unsupported values from supported values.
    \item \textbf{\Circ{} ($w^{\mathrm{C}}_t = w^{\mathrm{A}}_{1 + ((t-1+k)\bmod T_i)}$, $k \sim \mathrm{Unif}\{1,\dots,T_i-1\}$):} Averaging over the uniform random shift $k$, the expected per-token weight is $\E_k[w^{\mathrm{C}}_t] = \frac{T_i - w^{\mathrm{A}}_t}{T_i - 1}$, yielding an \emph{exact slightly negative} expected separation
    \begin{equation}
        \E_k\big[\Delta_w(w^{\mathrm{C}})\big] = -\frac{\Delta_p}{T_i - 1} \le 0,
    \end{equation}
    while strictly inflating the average squared token weight by $\frac{1}{T_i}\sum_{t=1}^{T_i} \E_k[(w^{\mathrm{C}}_t)^2 - 1] = \Var(p_i) > 0$.
    \item \textbf{\ValOnly{} ($w^{\mathrm{V}}_t = 1 + \mathbb{I}[t \in V_i] - \rho_V$):} While $\Delta_w(w^{\mathrm{V}}) = \frac{1 - \rho_V}{1 - \alpha} > 0$ separates values from syntax tokens, its within-value discrimination is identically zero: $\Delta_{w \mid V}(w^{\mathrm{V}}) = 0$.
\end{enumerate}
\end{theorem}

Theorem~\ref{thm:snr} yields two sharp, directly testable empirical predictions. First, despite matching \MethodShort{}'s exact token-weight histogram and variance $\Var(p_i)$, \Circ{} has zero (in fact $-\Delta_p/(T_i-1)$) directional alignment and adds pure random-weight variance, so it cannot inherit \MethodShort{}'s commission reduction or coherent gradient alignment. Second, \ValOnly{} tests whether shifting credit off syntax keys onto value slots suffices; because $\Delta_{w \mid V}(w^{\mathrm{V}}) = 0$, only a semantically localized tagger ($\Delta_{p \mid V} > 0$) can suppress distractor-copy errors without penalizing co-occurring supported values.

\begin{proposition}[Strict Dominance of Outcome-Asymmetric Gating]
\label{prop:asymmetry}
On any successful rollout ($r_i = 1, A_i > 0$), $E_i = \emptyset$ and every asserted token is supported. Applying symmetric reweighting $w^{\mathrm{sym}}_{it} = 1 - (p_{it} - \bar{p}_i)$ preserves $\frac{1}{T_i}\sum_t w^{\mathrm{sym}}_{it} = 1$ but yields zero error-vs-supported separation while inflating the squared weight norm by $\sum_{t=1}^{T_i} (w^{\mathrm{sym}}_{it})^2 - T_i = T_i\,\Var(p_i) \ge 0$ purely from tagger false-positive noise, and increases online tagger invocations by a factor of $1 + \frac{N_+}{N_-}$ (approximately $2\times$ in balanced mixed groups).
\end{proposition}

\begin{figure*}[t]
    \centering
    \includegraphics[width=0.96\textwidth]{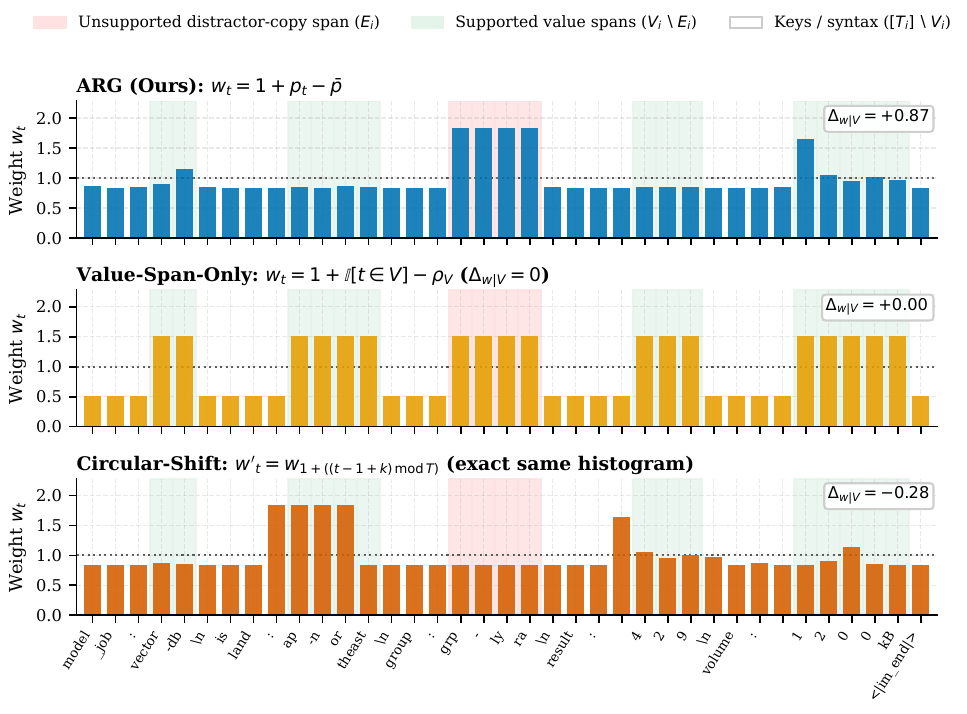}
    \vspace{-4pt}
    \caption{\textbf{Real token-level credit profile on a mixed-failure rollout (\texttt{Qwen2.5-1.5B-Instruct}, unseen \texttt{ml\_training\_job} domain).} Four of five asserted facts are supported (green), while a single distractor-copy span (\texttt{grp-lyra}, pink) causes $r_i = 0$. \textbf{Top:} \MethodShort{} concentrates negative credit sharply on the unsupported span ($\Delta_{w \mid V} = +0.87$) while holding supported values and keys near $0.84$. \textbf{Middle:} \ValOnly{} amplifies all value tokens identically ($\Delta_{w \mid V} = 0.00$), penalizing supported facts alongside errors. \textbf{Bottom:} \Circ{} preserves the exact token-weight histogram of \MethodShort{} but misaligns the peak onto a supported value ($\Delta_{w \mid V} = -0.28$).}
    \label{fig:method_weights}
\end{figure*}

\section{Experimental Setup}
\label{sec:setup_exp}

\paragraph{Benchmarks and strict zero-overlap splits.}
We evaluate \MethodShort{} across three complementary grounding regimes:
\begin{enumerate}[leftmargin=1.4em,itemsep=2pt,topsep=2pt]
    \item \textbf{Four-way disjoint grounded tool-log suite (\texttt{toollog}).} Each prompt presents four symmetric multi-field tool-log records (one target entity and three same-schema distractors) and asks for six exact key-value facts. To prevent schema or lexical memorization, \texttt{tagger\_fit}, \texttt{rl\_train}, \texttt{rl\_dev}, and \texttt{rl\_test} share \emph{zero} domains, schemas, entities, regions, owners, or prompt templates (400 / 600 / 200 / 400 items). Unseen evaluation panels use distinct random seeds (\texttt{seed=502} for the 24-seed unregularized study; \texttt{seed=503} for the 6-arm and 3B suites).
    \item \textbf{Real-world unseen-API function calling (\texttt{real\_fc}).} Constructed from \nolinkurl{NousResearch/hermes-function-calling-v1} (\texttt{func\_calling\_singleturn} and \texttt{glaive\_func\_calling}), filtered to multi-argument JSON \texttt{<tool\_call>} queries ($\ge 2$ arguments) and partitioned via connected components of co-occurring API names so that \emph{no function name ever appears in more than one split} (\texttt{tagger\_fit}: 313, \texttt{rl\_train}: 686, \texttt{rl\_dev}: 180, \texttt{rl\_test}: 257). A deterministic JSON span verifier scores exact function name and argument value grounding.
    \item \textbf{Non-circular zero-shot \textsc{RAGTruth} transfer.} To verify faithfulness transfer outside our training verifiers, we evaluate frozen base and RL-trained LoRA checkpoints zero-shot on 240 deduplicated \nolinkurl{wandb/RAGTruth-processed} test prompts (80 \textsc{QA}, 80 \textsc{Data2txt}, 80 \textsc{Summary}) using two independent external detectors: \textsc{LettuceDetect} (\nolinkurl{KRLabsOrg/lettucedect-base-modernbert-en-v1}; \citealp{kovacs2025lettucedetect}) and \textsc{MiniCheck} (\nolinkurl{lytang/MiniCheck-DeBERTa-v3-Large}; \citealp{tang2024minicheck}), alongside response length and refusal-rate guardrails.
\end{enumerate}

\paragraph{Backbones and frozen reread tagger validation.}
We test three instruction-tuned backbones spanning two model scales and two distinct model families: \texttt{Qwen/Qwen2.5-1.5B-Instruct}, \texttt{Qwen/Qwen2.5-3B-Instruct} \citep{qwen2024qwen25}, and \texttt{unsloth/Llama-3.2-3B-Instruct} \citep{grattafiori2024llama3}. For each (backbone, benchmark) pair, a single reread tagger is fine-tuned offline strictly on \texttt{tagger\_fit} (combining synthetic single-field corruptions and base on-policy rollouts on \texttt{tagger\_fit}), merged, permanently frozen, and audited on unseen \texttt{rl\_dev} on-policy mixed failures before any RL training begins. Table~\ref{tab:tagger_prep} confirms that all four frozen taggers attain $0.971\text{--}1.000$ on-policy known-value AUROC and $+0.411\text{--}+0.505$ circular-shift $\Delta\mathrm{AUROC}$ in $3.6\text{--}8.8$ minutes of one-time offline fitting, while remaining flat on pure omissions ($|w-1| \le 0.0053$).

\begin{table*}[t]
\centering
\caption{\textbf{Pre-RL Gate~0 calibration and frozen single-pass reread tagger validation} across all four (backbone, benchmark) pairs on strictly unseen \texttt{rl\_dev} splits (zero schema, entity, or API overlap with \texttt{tagger\_fit}). Every tagger is fitted once offline, merged, and frozen permanently before RL training.}
\label{tab:tagger_prep}
\vspace{2pt}
\resizebox{\textwidth}{!}{%
\begin{tabular}{llccccccc}
\toprule
Backbone & Benchmark & Base Acc & Base Comm & Val Tok F1 & On-Policy AUROC & Shift $\Delta$AUROC & Known-Val AUROC & Fit Time \\
\midrule
\texttt{Qwen2.5-1.5B} & \texttt{toollog} & 16.50\% & 25.50\% & 0.9420 & 0.9924 [0.985, 0.999] & +0.5053 & 0.9925 & 213.7s \\
\texttt{Qwen2.5-3B} & \texttt{toollog} & 26.00\% & 71.50\% & 0.9672 & 0.8994 [0.860, 0.939] & +0.4108 & 1.0000 & 526.7s \\
\texttt{Llama-3.2-3B} & \texttt{toollog} & 11.00\% & 60.50\% & 0.9837 & 0.9562 [0.936, 0.976] & +0.4712 & 0.9933 & 521.9s \\
\texttt{Qwen2.5-1.5B} & \texttt{real\_fc} & 7.22\% & 53.33\% & 0.8593 & 0.9647 [0.937, 0.985] & +0.4811 & 0.9710 & 325.2s \\
\bottomrule
\end{tabular}}
\end{table*}

\paragraph{Controls, fairness protocol, and statistical inference.}
All RL runs train rank-16 LoRA adapters ($\alpha = 32$ on $q,k,v,o$ projections; \citealp{hu2022lora}) using Dr.GRPO with $G = 4$, 2 PPO epochs ($\varepsilon = 0.2$), sampling temperature $T = 0.85$ with raw sampler-to-PPO log-prob verification ($\texttt{top\_k}=0$, $\texttt{top\_p}=1.0$, $\texttt{rep\_pen}=1.0$), and strictly matched active GPU wall-clock budgets that \emph{bill every millisecond of online tagger scoring}. Every (arm, seed) run executes in a fresh isolated Python/CUDA subprocess with cyclic execution-order balancing on the same physical GPU host. Every test prediction is independently re-verified against the deterministic verifier (zero mismatches across all studies). We report exact two-sided paired Student-$t$ 95\% confidence intervals, exact dynamic-programming two-sided sign-flip permutation $p$-values over integer prediction counts, and Holm-Bonferroni adjusted $p$-values across multi-arm contrasts.

\section{Main Experimental Results}
\label{sec:exp_main}

\subsection{24-Seed Unregularized Diagnostic Study: Falsifying the Weight-Variance Hypothesis}
\label{sec:stage1_ext}

Before testing our full six-arm KL-regularized protocol, we first examine a pre-registered 24-seed unregularized diagnostic study ($\beta = 0$, $B = 4$, $420\text{s}$ per run on Tesla T4; 72 isolated runs, 28,800 independently re-verified predictions on unseen \texttt{toollog} \texttt{seed=502}, without syntax-validity gating on parse failures). This high-power three-arm study (\Unif{}, \Circ{}, \MethodShort{}) directly tests Theorem~\ref{thm:snr}'s variance-versus-alignment prediction and isolates the exact failure modes of unregularized RLVR.

\begin{table*}[t]
\centering
\caption{\textbf{24-seed unregularized diagnostic study ($\beta = 0$, $B = 4$, Tesla T4, 72 isolated runs, 28,800 verified predictions on \texttt{toollog} \texttt{seed=502}).} Exact paired Student-$t$ 95\% CIs ($\mathrm{df}=23$) and exact DP two-sided sign-flip $p$-values. \Circ{} matches \MethodShort{}'s negative weight spread yet reverts to \Unif{} on both dynamics and errors, falsifying the weight-variance confound.}
\label{tab:stage1_ext}
\vspace{2pt}
\resizebox{\textwidth}{!}{%
\begin{tabular}{lccccccc}
\toprule
Arm (24 seeds, T4) & All-Fact Acc (\%) & Commission (\%) & Comm\,$\vert$\,PF (\%) & Pure Omit (\%) & Parse Fail (\%) & Weight Std & Ep1 Grad Norm \\
\midrule
\Unif{} & 73.35 $\pm$ 11.46 & 21.99 & 22.89 & 3.76 & 0.90 & 0.0000 & 0.08519 \\
\Circ{} & 72.90 $\pm$ 8.19 & 23.48 & 24.05 & 3.05 & 0.57 & 0.3144 & 0.08598 \\
\MethodShort{} (ungated) & \textbf{76.34} $\pm$ 8.89 & \textbf{18.55} & \textbf{19.95} & 3.71 & 1.40 & 0.3066 & \textbf{0.10979} \\
\midrule
\multicolumn{8}{l}{\textit{Paired Contrasts (24 seeds, exact Student-$t$ 95\% CI; exact DP two-sided sign-flip $p$):}} \\
\MethodShort{} $-$ \Circ{} & +3.45 $[-0.60, +7.50]$, $p{=}.0928$ & \textbf{$-$4.93} $[-7.69, -2.16]$, $\mathbf{p{=}.0018}$ & \textbf{$-$4.10} $[-7.02, -1.19]$, $\mathbf{p{=}.0093}$ & +0.66, $p{=}.542$ & +0.82, $p{=}.105$ & $-$0.0078 & \textbf{+0.0238} (24/24) \\
\MethodShort{} $-$ \Unif{} & +2.99 $[-2.35, +8.33]$, $p{=}.2724$ & \textbf{$-$3.44} $[-6.88, +0.004]$, $\mathbf{p{=}.0498}$ & $-$2.94, $p{=}.090$ & $-$0.05, $p{=}.969$ & +0.50, $p{=}.297$ & +0.3066 & \textbf{+0.0246} (23/24) \\
\Circ{} $-$ \Unif{} & $-$0.46 $[-6.00, +5.09]$, $p{=}.8703$ & +1.49 $[-2.29, +5.27]$, $p{=}.429$ & +1.17, $p{=}.537$ & $-$0.71, $p{=}.599$ & $-$0.32 & +0.3144 & +0.0008, $p{=}.710$ \\
\bottomrule
\end{tabular}}
\end{table*}

Table~\ref{tab:stage1_ext} establishes three mechanistic findings:
\begin{enumerate}[leftmargin=1.4em,itemsep=2pt,topsep=2pt]
    \item \textbf{Significant commission and distractor-copy reduction without omission collapse.} Relative to \Circ{}, \MethodShort{} reduces commission errors by \textbf{$-4.93$~pp} ($[-7.69, -2.16]$, exact $p = 0.00182$, 18/24 seeds) and pooled commission-or-parse-fail errors by \textbf{$-4.10$~pp} ($p = 0.00930$), cutting distractor-row value copies from $1{,}706$ to $1{,}348$ (out of $9{,}600$ responses per arm) while leaving pure omission unchanged ($3.71\%$ vs.\ $3.76\%$ \Unif{}) at only \textbf{2.46\%} online tagger overhead ($10.40\text{s} / 423.01\text{s}$, matched $72.58$ vs.\ $72.58$ optimizer steps).
    \item \textbf{Direct refutation of the weight-variance confound.} Although \Circ{} matches \MethodShort{}'s negative-advantage weight standard deviation ($0.3144$ vs.\ $0.3066$), \Circ{} is statistically indistinguishable from \Unif{} on accuracy ($-0.46$~pp, $p=0.870$), commission ($+1.49$~pp, $p=0.429$), epoch-1 pre-clip gradient norm ($0.08598$ vs.\ $0.08519$, $p=0.710$), and on-policy epoch-2 KL ($0.00472$ vs.\ $0.00489$). In contrast, preserving token alignment in \MethodShort{} raises epoch-1 gradient norm on \textbf{24/24 seeds} ($0.10979$, $p = 5 \times 10^{-6}$) and final shared-probe KL ($0.4908$ vs.\ $0.4166$, $p = 0.00183$), confirming Theorem~\ref{thm:snr}(3).
    \item \textbf{Two actionable failure modes of unregularized RLVR.} Despite the large commission drop, full accuracy in this $\beta=0, B=4$ study remained inconclusive ($+3.45$~pp $[-0.60, +7.50]$ vs.\ \Circ{}, $+2.99$~pp $[-2.35, +8.33]$ vs.\ \Unif{}) due to two concrete mechanisms: (i) unregularized small-batch updates triggered severe single-domain collapses ($<50\%$ accuracy in 7 domain-seed cells on \Unif{} and 3 on \MethodShort{}, with two seeds on \texttt{sat\_downlink} alone accounting for $59.5\%$ of the paired \MethodShort{}$-$\Unif{} sum of squares), inflating cross-seed SD to $8.9\text{--}11.5$~pp; and (ii) scoring syntactically malformed rollouts through the span tagger produced $+0.82$~pp extra parse failures ($1.40\%$ vs.\ $0.57\%$ \Circ{}).
\end{enumerate}

\subsection{Six-Arm Causal Attribution under KL-Regularized Syntax-Gated RLVR}
\label{sec:block_b}

Guided directly by the two failure modes identified in Section~\ref{sec:stage1_ext}, we pre-registered a full six-arm equal-wall-clock causal attribution study on unseen \texttt{toollog} \texttt{seed=503} ($N = 400$, zero overlap with prior test panels) across 12 paired seeds (\texttt{30..41}, 72 isolated runs on NVIDIA L4 BF16, 28,800 independently re-verified predictions with 0 mismatches and 0 hook anomalies). All six arms share identical hyperparameters ($B = 8$, $G = 4$, $\mathrm{lr} = 7\times 10^{-5}$, reference KL $\beta = 0.015$, $270\text{s}$ active wall-clock budget, and syntax-validity gating on parse failures) and cyclic execution-order balancing across positions $0\dots 5$.

\begin{table*}[t]
\centering
\caption{\textbf{Six-arm causal attribution study (\texttt{Qwen2.5-1.5B-Instruct}, \texttt{toollog} \texttt{seed=503}, 12 paired seeds, 72 isolated L4 runs, 28,800 verified predictions).} Top: per-arm means (and cross-seed SD on accuracy, domain collapses $<50\%$, and billed online tagging overhead). Bottom: exact paired Student-$t$ 95\% CIs ($\mathrm{df}=11$), exact DP sign-flip $p$-values, and Holm-Bonferroni adjusted $p_{\mathrm{Holm}}$ across all five \MethodShort{} $-$ Control contrasts.}
\label{tab:block_b}
\vspace{2pt}
\resizebox{\textwidth}{!}{%
\begin{tabular}{lccccccccc}
\toprule
Arm (12 paired seeds, L4) & Acc (\%) $\uparrow$ & Comm (\%) $\downarrow$ & Comm\,$\vert$\,PF $\downarrow$ & Distract (\%) $\downarrow$ & Recall (\%) $\uparrow$ & Omit (\%) & PF (\%) & Coll. & Tag (\%) \\
\midrule
\MethodShort{} (Ours) & \textbf{75.29} $\pm$ \textbf{7.04} & \textbf{18.83} & \textbf{21.02} & \textbf{14.52} & \textbf{88.83} & 3.69 & 2.19 & \textbf{0} & 1.39\% \\
\Sym{} & 72.10 $\pm$ 12.70 & 21.44 & 25.19 & 16.50 & 85.96 & 2.71 & 3.75 & 7 & 3.13\% \\
\Unif{} & 67.88 $\pm$ 8.65 & 27.42 & 30.06 & 22.94 & 83.58 & 2.06 & 2.65 & 6 & 0.00\% \\
\ValOnly{} & 67.44 $\pm$ 10.46 & 29.60 & 30.75 & 24.52 & 83.95 & 1.81 & 1.15 & 4 & 0.01\% \\
\Circ{} & 66.98 $\pm$ 10.17 & 29.94 & 31.46 & 25.60 & 83.35 & 1.56 & 1.52 & 5 & 1.43\% \\
\StrMis{} & 62.88 $\pm$ 11.25 & 32.15 & 34.85 & 25.96 & 81.62 & 2.27 & 2.71 & 6 & 0.01\% \\
\midrule
\multicolumn{10}{l}{\textit{Paired Contrasts (12 seeds, exact Student-$t$ 95\% CI; exact DP $p$ and Holm-adjusted $p_{\mathrm{Holm}}$):}} \\
\MethodShort{} $-$ \Unif{} & \multicolumn{2}{l}{\textbf{+7.42} $[+2.42, +12.42]$, $p_{\mathrm{H}}{=}.039$} & \multicolumn{2}{l}{\textbf{$-$8.58} $[-12.59, -4.58]$ (12/12), $\mathbf{p_{\mathrm{H}}{=}.0024}$} & \multicolumn{2}{l}{Distr: \textbf{$-$8.42} ($p{=}.001$)} & \multicolumn{3}{l}{Rec: \textbf{+5.25} ($p{=}.005$)} \\
\MethodShort{} $-$ \Circ{} & \multicolumn{2}{l}{\textbf{+8.31} $[+1.27, +15.35]$, $p{=}.024$} & \multicolumn{2}{l}{\textbf{$-$11.10} $[-18.02, -4.18]$ (11/12), $\mathbf{p_{\mathrm{H}}{=}.0039}$} & \multicolumn{2}{l}{Distr: \textbf{$-$11.08} ($p{=}.001$)} & \multicolumn{3}{l}{Rec: \textbf{+5.48} ($p{=}.015$)} \\
\MethodShort{} $-$ \ValOnly{} & \multicolumn{2}{l}{\textbf{+7.85} $[+0.43, +15.28]$, $p{=}.042$} & \multicolumn{2}{l}{\textbf{$-$10.77} $[-17.39, -4.15]$ (10/12), $\mathbf{p_{\mathrm{H}}{=}.0137}$} & \multicolumn{2}{l}{Distr: \textbf{$-$10.00} ($p{=}.001$)} & \multicolumn{3}{l}{Rec: \textbf{+4.88} ($p{=}.027$)} \\
\MethodShort{} $-$ \StrMis{} & \multicolumn{2}{l}{\textbf{+12.42} $[+4.22, +20.61]$, $p_{\mathrm{H}}{=}.027$} & \multicolumn{2}{l}{\textbf{$-$13.31} $[-20.95, -5.68]$ (10/12), $\mathbf{p_{\mathrm{H}}{=}.0132}$} & \multicolumn{2}{l}{Distr: \textbf{$-$11.44} ($p{=}.003$)} & \multicolumn{3}{l}{Rec: \textbf{+7.20} ($p{=}.006$)} \\
\MethodShort{} $-$ \Sym{} & \multicolumn{2}{l}{+3.19 $[-4.11, +10.49]$, $p{=}.367$} & \multicolumn{2}{l}{$-$2.60 $[-8.62, +3.41]$, $p{=}.420$} & \multicolumn{2}{l}{SD: \textbf{7.04} vs.\ 12.70} & \multicolumn{3}{l}{Tag: \textbf{2.25$\times$ faster}} \\
\bottomrule
\end{tabular}}
\end{table*}

\begin{figure*}[t]
    \centering
    \includegraphics[width=0.96\textwidth]{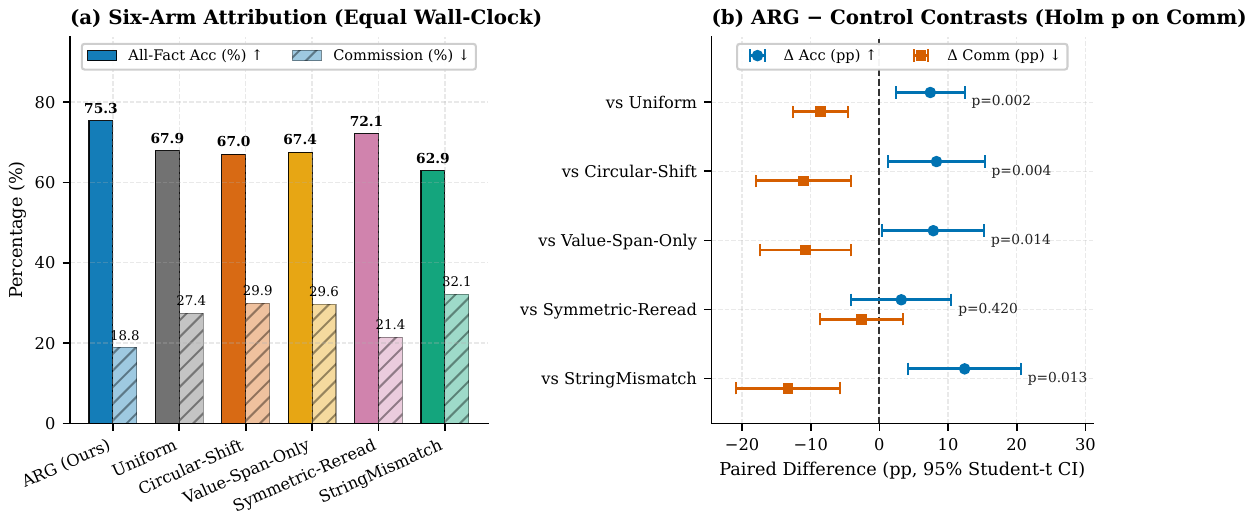}
    \vspace{-4pt}
    \caption{\textbf{Six-arm causal attribution (\texttt{Qwen2.5-1.5B-Instruct}, 12 paired seeds, equal 270s L4 budget).} \textbf{(a)} \MethodShort{} achieves the highest all-fact accuracy (75.29\%) and lowest commission rate (18.83\%) across all six arms. \textbf{(b)} Paired-seed 95\% Student-$t$ CIs for \MethodShort{} minus each control, annotated with Holm-Bonferroni adjusted exact sign-flip $p$-values on commission.}
    \label{fig:causal_attribution}
\end{figure*}

\begin{figure*}[t]
    \centering
    \includegraphics[width=0.96\textwidth]{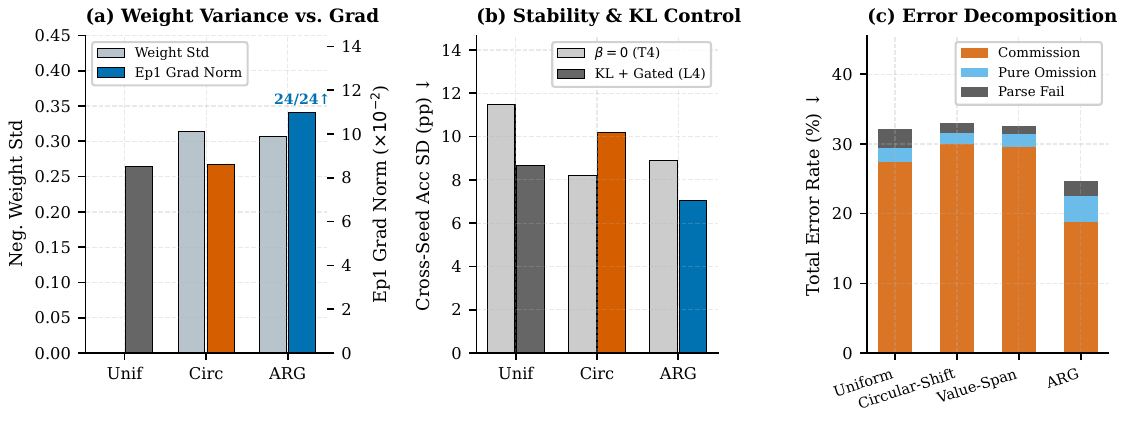}
    \vspace{-4pt}
    \caption{\textbf{Mechanistic verification across diagnostic and KL-regularized suites.} \textbf{(a)} In the 24-seed diagnostic study, \Circ{} matches \MethodShort{}'s weight spread yet matches \Unif{} on epoch-1 gradient norm, whereas \MethodShort{} raises gradient coherence on 24/24 seeds. \textbf{(b)} KL regularization and syntax-validity gating cut cross-seed accuracy SD on \MethodShort{} from 8.89 to 7.04~pp and eliminate domain collapses (0 vs.\ 4--7 across controls). \textbf{(c)} Unconditional error decomposition shows \MethodShort{} drives total error down strictly by suppressing commission without inducing omission or parse-failure collapse.}
    \label{fig:mechanistic}
\end{figure*}

Table~\ref{tab:block_b} and Figures~\ref{fig:causal_attribution}--\ref{fig:mechanistic} confirm every theoretical prediction from Section~\ref{sec:theory}:
\begin{enumerate}[leftmargin=1.4em,itemsep=2pt,topsep=2pt]
    \item \textbf{Dominance over standard RLVR (\Unif{}).} \MethodShort{} raises all-fact accuracy from $67.88\%$ to \textbf{$75.29\%$} (\textbf{$+7.42$~pp} $[+2.42, +12.42]$, $p_{\mathrm{Holm}} = 0.0391$) and required-fact recall by \textbf{$+5.25$~pp} ($p = 0.0054$, 11/12 seeds), while lowering commission on \textbf{12/12 paired seeds} by \textbf{$-8.58$~pp} ($[-12.59, -4.58]$, exact $p = 0.00049$, $p_{\mathrm{Holm}} = 0.00244$) and distractor copies by \textbf{$-8.42$~pp} ($p = 0.00098$) at \textbf{1.39\%} online tagging overhead. Syntax-validity gating completely resolves parse-failure leakage (\MethodShort{} $2.19\%$ vs.\ \Unif{} $2.65\%$, $p = 0.748$), and KL regularization drives domain collapses ($<50\%$) to \textbf{0} on \MethodShort{} versus $6$ on \Unif{}.
    \item \textbf{Eliminating non-semantic confounds (\Circ{}, \ValOnly{}, \StrMis{}).} Both \Circ{} ($-0.90$~pp vs.\ \Unif{}, $p = 0.771$) and \ValOnly{} ($-0.44$~pp vs.\ \Unif{}, $p = 0.902$) fail to improve over uniform RLVR, and \MethodShort{} beats every non-semantic control on commission after Holm correction ($p_{\mathrm{Holm}} = 0.0039$ vs.\ \Circ{}, $p_{\mathrm{Holm}} = 0.0137$ vs.\ \ValOnly{}, $p_{\mathrm{Holm}} = 0.0132$ vs.\ \StrMis{}) while cutting distractor-row copies by $10.0\text{--}11.4$~pp ($p \le 0.0034$). In particular, \StrMis{} suffers the worst accuracy ($62.88\%$, \MethodShort{} $+12.42$~pp, $p_{\mathrm{Holm}} = 0.0269$) because verbatim distractor copies are invisible to surface lexical matching, and \ValOnly{}'s null effect directly confirms Theorem~\ref{thm:snr}(4) ($\Delta_{w \mid V} = 0$).
    \item \textbf{Failure-only asymmetry outperforms \Sym{} at less than half the cost (Proposition~\ref{prop:asymmetry}).} Applying reversed reread weights to successful rollouts ($A_i > 0$) increases online tagging overhead by \textbf{2.25$\times$} ($3.13\%$ vs.\ $1.39\%$), nearly doubles cross-seed accuracy SD ($12.70$ vs.\ $7.04$~pp), triggers $7$ domain collapses vs.\ $0$ on \MethodShort{}, and trails \MethodShort{} on mean accuracy ($72.10\%$ vs.\ $75.29\%$), commission ($21.44\%$ vs.\ $18.83\%$), and parse failure ($3.75\%$ vs.\ $2.19\%$).
\end{enumerate}

\section{Generalization and Real-World Transfer}
\label{sec:exp_gen}

We next test how \MethodShort{} transfers across model scale, model family, real-world unseen-API multi-argument function calling, and external zero-shot free-form faithfulness benchmarks. Every training block uses the identical equal-wall-clock protocol ($270\text{s}$ per run, $B=8$, $G=4$, $\beta=0.015$, syntax-validity gating enabled, cyclic order balancing, fresh subprocess isolation, 0 re-verification mismatches).

\begin{table*}[t]
\centering
\caption{\textbf{Cross-scale (\texttt{Qwen2.5-3B}), cross-family (\texttt{Llama-3.2-3B}), and real-world unseen-API function calling (\texttt{real\_fc}, \texttt{Qwen2.5-1.5B})}, each across 8 paired seeds (32 isolated L4 runs per setting; 33{,}824 verified predictions total, 0 mismatches). \texttt{real\_fc} reports valid-JSON rate ($1 - \mathrm{PF}$) and argument recall alongside exact multi-argument call accuracy and pooled error (Comm\,$\vert$\,PF).}
\label{tab:generalization}
\vspace{2pt}
\resizebox{\textwidth}{!}{%
\begin{tabular}{llccccccc}
\toprule
Setting (8 seeds, 32 runs) & Arm & Acc (\%) $\uparrow$ & Comm (\%) $\downarrow$ & Distr / Rec (\%) & PF (\%) $\downarrow$ & Ep1 Grad & Ref KL & Tag (\%) \\
\midrule
\multirow{4}{*}{\shortstack[l]{\texttt{Qwen2.5-3B} \\ \texttt{toollog} ($\mathrm{lr}{=}5{\times}10^{-5}$)}}
& \Unif{} & 63.06 & 32.94 & Distr: 18.81 & \textbf{3.75} & 0.0621 & 0.109 & 0.00\% \\
& \Circ{} & 58.91 & 36.81 & Distr: 18.00 & 4.13 & 0.0647 & 0.101 & 1.44\% \\
& \ValOnly{} & 59.91 & 35.56 & Distr: 17.41 & 4.19 & 0.0791 & 0.094 & 0.00\% \\
& \MethodShort{} (Ours) & \textbf{63.28} & \textbf{30.84} & \textbf{Distr: 16.06} & 5.78 & 0.0735 & 0.102 & 1.37\% \\
\midrule
\multirow{4}{*}{\shortstack[l]{\texttt{Llama-3.2-3B} \\ \texttt{toollog} ($\mathrm{lr}{=}7{\times}10^{-5}$)}}
& \Unif{} & \textbf{77.97} & \textbf{20.84} & \textbf{Distr: 16.22} & \textbf{1.13} & 0.0502 & 0.082 & 0.00\% \\
& \Circ{} & 75.09 & 23.22 & Distr: 18.38 & 1.66 & 0.0528 & 0.077 & 2.52\% \\
& \ValOnly{} & 73.56 & 24.88 & Distr: 16.75 & 1.44 & 0.0608 & 0.087 & 0.01\% \\
& \MethodShort{} (Ours) & 75.47 & 22.56 & Distr: 17.13 & 1.88 & \textbf{0.0925} & \textbf{0.270} & 2.30\% \\
\midrule
\multirow{4}{*}{\shortstack[l]{\texttt{Qwen2.5-1.5B} \\ \texttt{real\_fc} (unseen APIs)}}
& \Unif{} & 6.23 & 91.39$^\dagger$ & Rec: 30.01 & 29.43 & 0.0119 & 0.012 & 0.00\% \\
& \Circ{} & 6.08 & 91.88$^\dagger$ & Rec: 30.88 & 26.70 & 0.0128 & 0.020 & 0.22\% \\
& \ValOnly{} & 6.66 & 90.47$^\dagger$ & Rec: 30.46 & 27.33 & 0.0133 & 0.015 & 0.00\% \\
& \MethodShort{} (Ours) & \textbf{6.91} & \textbf{89.98}$^\dagger$ & \textbf{Rec: 32.82} & \textbf{23.35} & \textbf{0.0157} & 0.024 & 0.22\% \\
\bottomrule
\multicolumn{9}{l}{\footnotesize $^\dagger$For \texttt{real\_fc}, column reports pooled Comm\,$\vert$\,PF (\%) because parse failures and commissions are mutually exclusive.}
\end{tabular}}
\end{table*}

\begin{figure*}[t]
    \centering
    \includegraphics[width=0.96\textwidth]{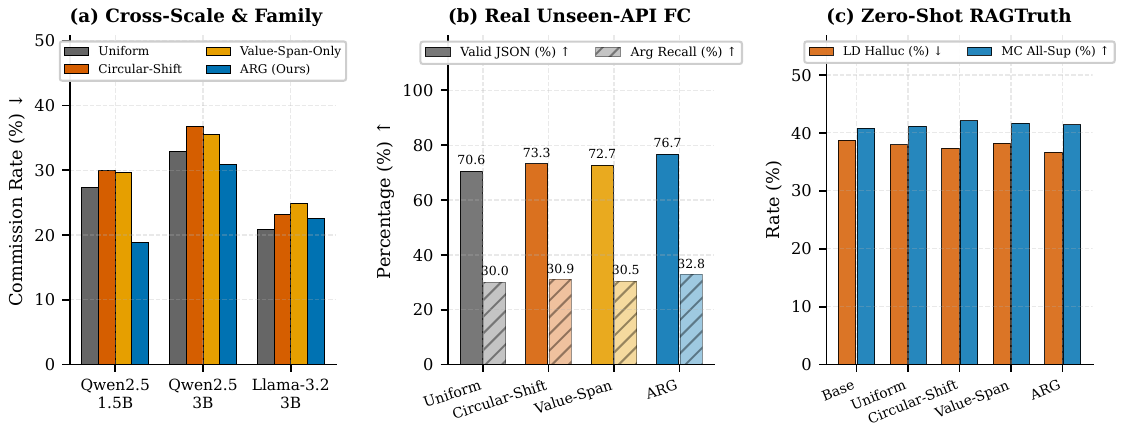}
    \vspace{-4pt}
    \caption{\textbf{Generalization across scale, family, unseen APIs, and zero-shot \textsc{RAGTruth}.} \textbf{(a)} Commission rates across \texttt{Qwen2.5-1.5B}, \texttt{Qwen2.5-3B}, and \texttt{Llama-3.2-3B}. \textbf{(b)} Real-world unseen-API function calling (\texttt{real\_fc}): \MethodShort{} leads all controls on both valid-JSON rate (76.7\%) and argument recall (32.8\%). \textbf{(c)} Non-circular zero-shot \textsc{RAGTruth} (\texttt{real\_fc}-trained LoRA policies + base) evaluated by external \textsc{LettuceDetect} and \textsc{MiniCheck}.}
    \label{fig:generalization}
\end{figure*}

\paragraph{Cross-scale (\texttt{Qwen2.5-3B}) and cross-family (\texttt{Llama-3.2-3B}) dynamics.}
Table~\ref{tab:generalization} and Figure~\ref{fig:generalization}(a) reveal a consistent mechanistic pattern across all backbones alongside an important step-size boundary condition:
\begin{itemize}[leftmargin=1.4em,itemsep=2pt,topsep=2pt]
    \item On \texttt{Qwen2.5-3B} ($\mathrm{lr}=5\times 10^{-5}$, reaching 35.8 optimizer steps in $270\text{s}$), \MethodShort{} ranks first across all four arms on accuracy ($63.28\%$, median $66.88\%$ vs.\ $63.88\%$ \Unif{}), commission ($30.84\%$ vs.\ $32.94\%$ \Unif{}, $35.56\%$ \ValOnly{}, $36.81\%$ \Circ{}), and distractor copies ($16.06\%$ vs.\ $18.81\%$ \Unif{}) at only $1.37\%$ online tagging overhead.
    \item On \texttt{Llama-3.2-3B} at the larger learning rate ($\mathrm{lr}=7\times 10^{-5}$), \MethodShort{} still outperforms both \Circ{} ($+0.38$~pp acc, $-0.66$~pp comm, $-1.25$~pp distractor-copy) and \ValOnly{} ($+1.91$~pp acc, $-2.31$~pp comm) with zero domain collapses, while trailing \Unif{} by a non-significant $-2.50$~pp ($[-9.66, +4.66]$, $p = 0.484$, 4 wins / 4 losses). Crucially, the mechanistic telemetry pinpoints the exact cause: across all five studies, \Circ{} reverts to \Unif{}'s epoch-1 gradient norm ($0.0528$ vs.\ $0.0502$ on \texttt{Llama-3.2-3B}), whereas \MethodShort{} amplifies coherent gradient norm by \textbf{1.84$\times$} ($0.0925$), pushing on-policy reference KL to \textbf{3.31$\times$} \Unif{} ($0.270$ vs.\ $0.082$) and epoch-2 PPO KL to $1.97\times$ ($0.0144$ vs.\ $0.0073$). This highlights a practical trade-off: coherent token-level credit increases effective step size, so architectures sensitive to high KL benefit from pairing \MethodShort{} with a matched trust-region learning rate or stronger $\beta$.
\end{itemize}

\paragraph{Real-world unseen-API function calling (\texttt{real\_fc}).}
On strictly function-name-disjoint \texttt{Hermes/Glaive} multi-argument tool calling (base greedy acc $7.22\%$, mixed-group rate $7.78\%$, averaging 21.5 active optimizer steps in $270\text{s}$), \MethodShort{} leads all controls on every aggregate metric (Table~\ref{tab:generalization}, Figure~\ref{fig:generalization}b): exact multi-argument call accuracy ($6.91\%$ vs.\ $6.23\%$ \Unif{} and $6.08\%$ \Circ{}; prompt-clustered bootstrap 95\% CIs $[+0.15, +1.31]$~pp and $[+0.19, +1.61]$~pp), argument recall ($32.82\%$ vs.\ $30.01\%$ \Unif{}, $+2.81$~pp), pooled error ($89.98\%$ vs.\ $91.39\%$ \Unif{} and $91.88\%$ \Circ{}), and valid-JSON rate ($76.65\%$ vs.\ $70.57\%$ \Unif{}, $+6.08$~pp), at just \textbf{0.22\%} online tagging overhead.

\paragraph{Non-circular zero-shot \textsc{RAGTruth} faithfulness transfer.}
Table~\ref{tab:ragtruth} evaluates frozen base \texttt{Qwen2.5-1.5B} alongside 24 saved RLVR LoRA policies (3 seeds $\times$ 4 arms from both \texttt{toollog} and \texttt{real\_fc}) on 240 deduplicated \textsc{RAGTruth} prompts (6{,}000 responses total), scored by two completely external evaluators (\textsc{LettuceDetect} and \textsc{MiniCheck}). Every RLVR arm maintains full response length ($93.8\text{--}96.2$ words vs.\ $95.8$ base) with $0.00\%$ refusal, ruling out brevity or abstention shortcuts. Both \texttt{toollog}-trained and \texttt{real\_fc}-trained \MethodShort{} strictly improve over base on both detectors, with \texttt{real\_fc}-\MethodShort{} achieving the lowest overall \textsc{LettuceDetect} hallucination rate across all evaluated policies ($36.67\%$, $-2.08$~pp vs.\ base; $5.83\%$ on \textsc{Summary}). Across structured-RLVR arms, zero-shot free-form prose differences remain modest ($\sim 1\text{--}2$~pp), confirming that \MethodShort{} transfers cleanly without over-specializing to structured syntax while suggesting that large gains on open-ended RAG require training directly on free-form grounding objectives.

\begin{table}[t]
\centering
\caption{\textbf{Zero-shot \textsc{RAGTruth} faithfulness} ($N = 240$ prompts: 80 \textsc{QA}, 80 \textsc{Data2txt}, 80 \textsc{Summary}; mean over 3 seeds per arm; 6{,}000 responses scored by external \textsc{LettuceDetect} and \textsc{MiniCheck}). Zero refusal ($0.00\%$) across all policies.}
\label{tab:ragtruth}
\vspace{2pt}
\resizebox{\columnwidth}{!}{%
\begin{tabular}{llcccc}
\toprule
Train Source & Policy & LD Halluc $\downarrow$ & LD Summ $\downarrow$ & MC AllSup $\uparrow$ & Words \\
\midrule
--- & Base & 38.75\% & 8.75\% & 40.83\% & 95.8 \\
\midrule
\multirow{4}{*}{\texttt{toollog}}
& \Unif{} & 37.36\% & 9.58\% & 41.94\% & 94.0 \\
& \Circ{} & 37.64\% & 10.83\% & 40.56\% & 95.6 \\
& \ValOnly{} & 36.81\% & 6.67\% & \textbf{43.47\%} & 94.7 \\
& \MethodShort{} & 38.06\% & 9.17\% & 41.11\% & 93.8 \\
\midrule
\multirow{4}{*}{\texttt{real\_fc}}
& \Unif{} & 37.92\% & 7.50\% & 41.11\% & 95.4 \\
& \Circ{} & 37.36\% & 9.58\% & 42.08\% & 94.9 \\
& \ValOnly{} & 38.19\% & 6.25\% & 41.67\% & 96.2 \\
& \MethodShort{} & \textbf{36.67\%} & \textbf{5.83\%} & 41.39\% & 95.4 \\
\bottomrule
\end{tabular}}
\end{table}

\section{Related Work}
\label{sec:related}

\paragraph{Group-relative RLVR and credit assignment.}
GRPO \citep{shao2024deepseekmath,deepseek2025r1}, Dr.GRPO \citep{liu2025drgrpo}, and DAPO \citep{yu2025dapo} eliminate the value critic in PPO \citep{schulman2017ppo} for verifiable post-training \citep{lambert2024tulu3}, but assign identical sequence advantages to all tokens. Prior work refines RLVR credit assignment via step-level PRMs \citep{lightman2024letsverify,zheng2024processbench}, Monte Carlo rollout estimation (VinePPO; \citealp{kazemnejad2024vineppo}), implicit process rewards (PRIME; \citealp{cui2025prime}), learned token-level value functions \citep{manvi2026incontextvalue}, or surprisal-based entropy reweighting (STARE; \citealp{luo2026stare}). In contrast, \MethodShort{} introduces no trainable critic, no rollout tree search, no auxiliary process reward term, and zero tuning hyperparameters: it solely redistributes the existing verifiable outcome advantage on valid failed trajectories using a frozen single-pass forward model.

\paragraph{Factuality-oriented RL and span hallucination detection.}
Fine-grained RLHF \citep{wu2023finegrained}, KnowRL \citep{ren2025knowrl}, factuality-aware reasoning RL \citep{li2025reasoninghallucinate}, and FARCA \citep{xie2026farca} incorporate factual supervision into RL rewards or credit estimators, typically requiring multi-component reward weighting or external fact-checkers during training. Parallel work develops dedicated faithfulness benchmarks and detectors---including FActScore \citep{min2023factscore}, RAGTruth \citep{niu2024ragtruth}, MiniCheck \citep{tang2024minicheck}, and LettuceDetect \citep{kovacs2025lettucedetect}. \MethodShort{} bridges these lines by showing that a lightweight frozen single-pass reread span tagger can act as a pure, mean-one credit redistributor inside RLVR at under 3\% online wall-clock cost, while keeping training verifiers completely disjoint from external zero-shot faithfulness evaluators (\textsc{LettuceDetect} and \textsc{MiniCheck}) at test time.

\section{Conclusion and Limitations}
\label{sec:conclusion}

We introduced \Method{} (\MethodShort{}), a zero-hyperparameter token-level credit assignment rule for grounded RLVR that applies a frozen single-pass reread span tagger strictly to syntactically valid mixed-group failures via mean-one centered weights $w_{it} = 1 + p_{it} - \bar{p}_i$. Our theoretical analysis establishes exact sequence-credit conservation, strict bounds in $[1/T_i, 2 - 1/T_i]$, exact separation over \Circ{} and \ValOnly{} controls, and variance-and-cost dominance over \Sym{}. Across 252 isolated RLVR runs and 102{,}224 independently re-verified predictions, \MethodShort{} delivers statistically significant Holm-adjusted commission reductions ($-8.58$ to $-13.31$~pp across controls, $p_{\mathrm{Holm}} \le 0.0137$), $+7.42$~pp all-fact accuracy over standard Dr.GRPO ($p_{\mathrm{Holm}} = 0.0391$), zero domain collapses, and $0.22\%\text{--}2.46\%$ online wall-clock overhead.

\paragraph{Limitations.}
Three concrete scope boundaries merit attention. First, offline tagger fitting requires a small source-disjoint span-labeled split (\texttt{tagger\_fit}, $3.6\text{--}8.8$ minutes on one L4 GPU) and holds a separate frozen backbone in memory during RL ($+2.9$~GB at 1.5B, $+5.8$~GB at 3B). Second, because coherent error-span credit increases effective gradient norm by $1.2\text{--}1.8\times$, learning rates tuned for uniform RLVR can push KL-sensitive backbones (such as \texttt{Llama-3.2-3B} at $\mathrm{lr}=7\times 10^{-5}$) into higher reference KL; pairing \MethodShort{} with adaptive or slightly tighter trust-region step sizes is an important avenue for future work. Third, zero-shot transfer from structured RLVR tasks to open-ended \textsc{RAGTruth} prose preserves full faithfulness without brevity collapse but yields only modest $1\text{--}2$~pp shifts; extending \MethodShort{} directly to free-form claim-verified RLVR remains open.

\FloatBarrier
\bibliographystyle{plainnat}
\bibliography{references}

@article{shao2024deepseekmath,
  title={{DeepSeekMath}: Pushing the Limits of Mathematical Reasoning in Open Language Models},
  author={Shao, Zhihong and Wang, Peiyi and Zhu, Qihao and Xu, Runxin and Song, Junxiao and Bi, Xiao and Zhang, Haowei and Zhang, Mingchuan and Li, Y. K. and Wu, Y. and Guo, Daya},
  journal={arXiv preprint arXiv:2402.03300},
  year={2024}
}

@article{liu2025drgrpo,
  title={Understanding {R1-Zero}-Like Training: A Critical Perspective},
  author={Liu, Zichen and Chen, Changyu and Li, Wenjun and Qi, Penghui and Pang, Tianyu and Du, Chao and Lee, Wee Sun and Lin, Min},
  journal={arXiv preprint arXiv:2503.20783},
  year={2025}
}

@article{deepseek2025r1,
  title={{DeepSeek-R1}: Incentivizing Reasoning Capability in {LLMs} via Reinforcement Learning},
  author={{DeepSeek-AI} and Guo, Daya and Yang, Dejian and Zhang, Haowei and Song, Junxiao and Wang, Peiyi and others},
  journal={arXiv preprint arXiv:2501.12948},
  year={2025}
}

@article{schulman2017ppo,
  title={Proximal Policy Optimization Algorithms},
  author={Schulman, John and Wolski, Filip and Dhariwal, Prafulla and Radford, Alec and Klimov, Oleg},
  journal={arXiv preprint arXiv:1707.06347},
  year={2017}
}

@inproceedings{hu2022lora,
  title={{LoRA}: Low-Rank Adaptation of Large Language Models},
  author={Hu, Edward J. and Shen, Yelong and Wallis, Phillip and Allen-Zhu, Zeyuan and Li, Yuanzhi and Wang, Shean and Wang, Lu and Chen, Weizhu},
  booktitle={International Conference on Learning Representations (ICLR)},
  year={2022},
  note={arXiv:2106.09685}
}

@article{lambert2024tulu3,
  title={{Tulu 3}: Pushing Frontiers in Open Language Model Post-Training},
  author={Lambert, Nathan and Morrison, Jacob and Pyatkin, Valentina and Huang, Shengyi and Ivison, Hamish and Brahman, Faeze and Miranda, Lester James V. and Liu, Alisa and Dziri, Nouha and Lyu, Shane and Gu, Yuling and Malik, Saumya and Graf, Victoria and Hwang, Jena D. and Yang, Jiangjiang and Bras, Ronan Le and Tafjord, Oyvind and Wilhelm, Chris and Soldaini, Luca and Smith, Noah A. and Wang, Yizhong and Dasigi, Pradeep and Hajishirzi, Hannaneh},
  journal={arXiv preprint arXiv:2411.15124},
  year={2024}
}

@article{yu2025dapo,
  title={{DAPO}: An Open-Source {LLM} Reinforcement Learning System at Scale},
  author={Yu, Qiying and Zhang, Zheng and Zhu, Ruofei and Yuan, Yufeng and Zuo, Xiaochen and Yue, Yu and Dai, Weinan and Fan, Tiantian and Liu, Gaohong and Liu, Lingjun and others},
  journal={arXiv preprint arXiv:2503.14476},
  year={2025}
}

@article{cui2025prime,
  title={Process Reinforcement through Implicit Rewards},
  author={Cui, Ganqu and Yuan, Lifan and Wang, Zefan and Wang, Hanbin and Zhang, Yuchen and Chen, Jiacheng and Li, Wendi and He, Bingxiang and Fan, Yuchen and Yu, Tianyu and Xu, Qixin and Chen, Weize and Yuan, Jiarui and Chen, Huayu and Zhang, Kaiyan and Lv, Xingtai and Wang, Shuo and Yao, Yuan and Han, Xu and Peng, Hao and Cheng, Yu and Liu, Zhiyuan and Sun, Maosong and Zhou, Bowen and Ding, Ning},
  journal={arXiv preprint arXiv:2502.01456},
  year={2025}
}

@article{kazemnejad2024vineppo,
  title={{VinePPO}: Refining Credit Assignment in {RL} Training of {LLMs}},
  author={Kazemnejad, Amirhossein and Aghajohari, Milad and Portelance, Eva and Sordoni, Alessandro and Reddy, Siva and Courville, Aaron and Le Roux, Nicolas},
  journal={arXiv preprint arXiv:2410.01679},
  year={2024}
}

@inproceedings{lightman2024letsverify,
  title={Let's Verify Step by Step},
  author={Lightman, Hunter and Kosaraju, Vineet and Burda, Yura and Edwards, Harri and Baker, Bowen and Lee, Teddy and Leike, Jan and Schulman, John and Sutskever, Ilya and Cobbe, Karl},
  booktitle={International Conference on Learning Representations (ICLR)},
  year={2024},
  note={arXiv:2305.20050}
}

@article{zheng2024processbench,
  title={{ProcessBench}: Identifying Process Errors in Mathematical Reasoning},
  author={Zheng, Chujie and Zhang, Zhenru and Zhang, Beichen and Lin, Runji and Lu, Keming and Yu, Bowen and Liu, Dayiheng and Zhou, Jingren and Lin, Junyang},
  journal={arXiv preprint arXiv:2412.06559},
  year={2024}
}

@inproceedings{wu2023finegrained,
  title={Fine-Grained Human Feedback Gives Better Rewards for Language Model Training},
  author={Wu, Zeqiu and Hu, Yushi and Shi, Weijia and Dziri, Nouha and Suhr, Alane and Ammanabrolu, Prithviraj and Smith, Noah A. and Ostendorf, Mari and Hajishirzi, Hannaneh},
  booktitle={Advances in Neural Information Processing Systems (NeurIPS)},
  year={2023},
  note={arXiv:2306.01693}
}

@inproceedings{niu2024ragtruth,
  title={{RAGTruth}: A Hallucination Corpus for Developing Trustworthy Retrieval-Augmented Language Models},
  author={Niu, Cheng and Wu, Yuanhao and Zhu, Juno and Xu, Siliang and Shum, Kashun and Zhong, Randy and Song, Juntong and Zhang, Tong},
  booktitle={Proceedings of the 62nd Annual Meeting of the Association for Computational Linguistics (ACL)},
  year={2024},
  note={arXiv:2401.00396}
}

@article{kovacs2025lettucedetect,
  title={{LettuceDetect}: A Hallucination Detection Framework for {RAG} Applications},
  author={Kov{\'a}cs, {\'A}d{\'a}m and Recski, G{\'a}bor},
  journal={arXiv preprint arXiv:2502.17125},
  year={2025}
}

@inproceedings{tang2024minicheck,
  title={{MiniCheck}: Efficient Fact-Checking of {LLMs} on Grounding Documents},
  author={Tang, Liyan and Laban, Philippe and Durrett, Greg},
  booktitle={Proceedings of the 2024 Conference on Empirical Methods in Natural Language Processing (EMNLP)},
  year={2024},
  note={arXiv:2404.10774}
}

@inproceedings{min2023factscore,
  title={{FActScore}: Fine-grained Atomic Evaluation of Factual Precision in Long Form Text Generation},
  author={Min, Sewon and Krishna, Kalpesh and Lyu, Xinxi and Lewis, Mike and Yih, Wen-tau and Koh, Pang Wei and Iyyer, Mohit and Zettlemoyer, Luke and Hajishirzi, Hannaneh},
  booktitle={Proceedings of the 2023 Conference on Empirical Methods in Natural Language Processing (EMNLP)},
  year={2023},
  note={arXiv:2305.14251}
}

@article{qwen2024qwen25,
  title={{Qwen2.5} Technical Report},
  author={{Qwen Team} and Yang, An and Yang, Baosong and Zhang, Beichen and Hui, Binyuan and Zheng, Bo and others},
  journal={arXiv preprint arXiv:2412.15115},
  year={2024}
}

@article{grattafiori2024llama3,
  title={The {Llama 3} Herd of Models},
  author={Grattafiori, Aaron and Dubey, Abhimanyu and Jauhri, Abhinav and Pandey, Abhinav and Kadian, Abhishek and Al-Dahle, Ahmad and others},
  journal={arXiv preprint arXiv:2407.21783},
  year={2024}
}

@article{ren2025knowrl,
  title={{KnowRL}: Exploring Knowledgeable Reinforcement Learning for Factuality},
  author={Ren, Baochang and Qiao, Shuofei and Zheng, Da and Chen, Huajun and Zhang, Ningyu},
  journal={arXiv preprint arXiv:2506.19807},
  year={2025}
}

@article{li2025reasoninghallucinate,
  title={Reasoning Models Hallucinate More: Factuality-Aware Reinforcement Learning for Large Reasoning Models},
  author={Li, Junyi and Ng, Hwee Tou},
  journal={arXiv preprint arXiv:2505.24630},
  year={2025}
}

@article{xie2026farca,
  title={{FARCA}: Fact-Aligned Reliability-Aware Credit Assignment for Reinforcement Learning with Factual Supervision},
  author={Xie, Qiming and Zheng, Wenjie and Shen, Xiangqing and Xia, Rui},
  journal={arXiv preprint arXiv:2608.24350},
  year={2026}
}

@article{luo2026stare,
  title={{STARE}: Surprisal-Guided Token-Level Advantage Reweighting for Policy Entropy Stability},
  author={Luo, Haipeng and Sun, Qingfeng and Wu, Songli and Xu, Can and Deng, Wenfeng and Hu, Han and Tang, Yansong},
  journal={arXiv preprint arXiv:2606.19236},
  year={2026}
}

@article{manvi2026incontextvalue,
  title={Token-Level Credit Assignment via In-Context Value Learning},
  author={Manvi, Rohin and Hong, Joey and Frans, Kevin and Levine, Sergey},
  journal={arXiv preprint arXiv:2611.35388},
  year={2026}
}

\clearpage
\appendix

\section{Proofs of Theoretical Results}
\label{app:proofs}

\begin{proof}[Proof of Proposition~\ref{prop:conservation}]
(1) Directly by linearity,
$\frac{1}{T_i}\sum_{t=1}^{T_i} w_{it} = 1 + \frac{1}{T_i}\sum_{t=1}^{T_i} p_{it} - \bar{p}_i = 1$,
so $\sum_{t=1}^{T_i} a_{it} = A_i \sum_{t=1}^{T_i} w_{it} = T_i A_i$.
(2) Write $w_{it} = 1 + \big(1 - \frac{1}{T_i}\big)p_{it} - \frac{1}{T_i}\sum_{s \neq t} p_{is}$. Since $p_{is} \in [0, 1]$ for every $s \in \{1,\dots,T_i\}$, we have $0 \le \frac{1}{T_i}\sum_{s \neq t} p_{is} \le \frac{T_i - 1}{T_i}$, and therefore
\[
\frac{1}{T_i} = 1 - \frac{T_i - 1}{T_i} \le w_{it} \le 1 + \Big(1 - \frac{1}{T_i}\Big) = 2 - \frac{1}{T_i}.
\]
Both bounds are strict elements of $(0, 2)$ for every finite $T_i \ge 1$, with equality on the left iff $p_{it} = 0$ and $p_{is} = 1$ for all $s \neq t$, and on the right iff $p_{it} = 1$ and $p_{is} = 0$ for all $s \neq t$.
(3) For any $t, s$, $w_{it} - w_{is} = (1 + p_{it} - \bar{p}_i) - (1 + p_{is} - \bar{p}_i) = p_{it} - p_{is}$, establishing strict rank preservation; when $p_{it} \equiv c$, $\bar{p}_i = c$ and $w_{it} \equiv 1$.
\end{proof}

\begin{proof}[Proof of Theorem~\ref{thm:snr}]
(1) Immediate from $w^{\mathrm{U}}_t \equiv 1$.
(2) Because $w^{\mathrm{A}}_t = 1 + p_{it} - \bar{p}_i$ adds the sequence-constant shift $1 - \bar{p}_i$ to every token, subtracting means over any two subsets $A, B \subseteq [T_i]$ cancels $1 - \bar{p}_i$:
\[
\Delta_w(w^{\mathrm{A}}) = \frac{1}{|E_i|}\sum_{t \in E_i} p_{it} - \frac{1}{|S_i|}\sum_{t \in S_i} p_{it} = \mu_E - \mu_S = \Delta_p,
\]
and analogously $\Delta_{w \mid V}(w^{\mathrm{A}}) = \mu_E - \mu_{V \setminus E} = \Delta_{p \mid V}$. Letting $e_t = \mathbb{I}[t \in E_i]$ with $\bar{e} = \alpha$, we have $\bar{p}_i = \alpha \mu_E + (1-\alpha)\mu_S$, so
\begin{align*}
\frac{1}{T_i}\sum_{t=1}^{T_i}(w^{\mathrm{A}}_t - 1)e_t &= \alpha(\mu_E - \bar{p}_i) \\
&= \alpha(1-\alpha)(\mu_E - \mu_S) = \alpha(1-\alpha)\Delta_p.
\end{align*}
Under population calibration ($\E[e \mid p] = p$), $\mathrm{Cov}(p, e) = \E[p\E[e\mid p]] - (\E[p])^2 = \Var(p)$, yielding $\E[p \mid e=1] - \E[p \mid e=0] = \Var(p)/[\E[e](1-\E[e])] > 0$ for any non-constant $p$.
(3) For any fixed token position $t \in [T_i]$, as $k$ ranges uniformly over $\{1, \dots, T_i - 1\}$, the shifted index $1 + ((t-1+k)\bmod T_i)$ visits every element of $[T_i] \setminus \{t\}$ exactly once. Using $\sum_{s=1}^{T_i} w^{\mathrm{A}}_s = T_i$,
\[
\E_k[w^{\mathrm{C}}_t] = \frac{1}{T_i - 1}\sum_{s \neq t} w^{\mathrm{A}}_s = \frac{T_i - w^{\mathrm{A}}_t}{T_i - 1}.
\]
Taking the difference of means over $E_i$ and $S_i$ gives
\begin{align*}
\E_k[\Delta_w(w^{\mathrm{C}})] &= \frac{1}{|E_i|}\sum_{t \in E_i} \frac{T_i - w^{\mathrm{A}}_t}{T_i - 1} - \frac{1}{|S_i|}\sum_{t \in S_i} \frac{T_i - w^{\mathrm{A}}_t}{T_i - 1} \\
&= -\frac{\Delta_w(w^{\mathrm{A}})}{T_i - 1} = -\frac{\Delta_p}{T_i - 1}.
\end{align*}
For the second moment, $\E_k[(w^{\mathrm{C}}_t)^2] = \frac{1}{T_i - 1}\big(\sum_{s=1}^{T_i} (w^{\mathrm{A}}_s)^2 - (w^{\mathrm{A}}_t)^2\big)$. Averaging over $t = 1, \dots, T_i$ cancels the factor $T_i - 1$:
\begin{align*}
\frac{1}{T_i}\sum_{t=1}^{T_i}\E_k[(w^{\mathrm{C}}_t)^2] - 1 &= \frac{1}{T_i}\sum_{s=1}^{T_i} (w^{\mathrm{A}}_s)^2 - 1 \\
&= \Var(w^{\mathrm{A}}) = \Var(p_i).
\end{align*}
(4) For $w^{\mathrm{V}}_t = 1 + \mathbb{I}[t \in V_i] - \rho_V$, every token $t \in V_i$ receives identical weight $2 - \rho_V$, while every $t \notin V_i$ receives $1 - \rho_V$. Since $E_i \subseteq V_i$, every token in $E_i$ and every token in $V_i \setminus E_i$ has weight $2 - \rho_V$, so $\Delta_{w \mid V}(w^{\mathrm{V}}) = 0$. Across $S_i = (V_i \setminus E_i) \cup ([T_i] \setminus V_i)$, a fraction $\frac{T_i - n_V}{T_i - n_E} = \frac{1 - \rho_V}{1 - \alpha}$ lies outside $V_i$, yielding $\Delta_w(w^{\mathrm{V}}) = \frac{1 - \rho_V}{1 - \alpha}$.
\end{proof}

\begin{proof}[Proof of Proposition~\ref{prop:asymmetry}]
When $r_i = 1$, $E_i = \emptyset$, so any non-constant $w^{\mathrm{sym}}_{it} = 1 - (p_{it} - \bar{p}_i)$ preserves $\frac{1}{T_i}\sum_t w^{\mathrm{sym}}_{it} = 1$ while
\begin{align*}
&\sum_{t=1}^{T_i} (w^{\mathrm{sym}}_{it})^2 - T_i \\
&\quad = \sum_{t=1}^{T_i} \big(1 - 2(p_{it} - \bar{p}_i) + (p_{it} - \bar{p}_i)^2\big) - T_i \\
&\quad = \sum_{t=1}^{T_i} (p_{it} - \bar{p}_i)^2 = T_i\,\Var(p_i) \ge 0.
\end{align*}
Let $N_+$ and $N_-$ denote the counts of positive-advantage ($A_i > 0$) and valid negative-advantage ($A_i < 0$) rollouts in mixed groups. \MethodShort{} invokes the tagger $N_-$ times whereas \Sym{} invokes it $N_- + N_+ = (1 + N_+/N_-)N_-$ times.
\end{proof}

\section{Compute Accounting and Experimental Integrity Ledger}
\label{app:compute}

Table~\ref{tab:compute_ledger} summarizes all 252 isolated RLVR runs and 102{,}224 independently verified predictions across our experimental suite. Every training run executed in a fresh Python/CUDA subprocess with single-initialization activation checkpointing (\texttt{emb\_hooks == [0, 1, 1]} across 100\% of runs), deterministic raw-prediction JSONL logging, and zero-mismatch independent verification against the exact program verifier. All distinct protocols (the unregularized 24-seed T4 diagnostic study, the 3-seed L4 calibration pilot on disjoint \texttt{seed=599}, the pre-registered 6-arm 12-seed L4 attribution study on \texttt{seed=503}, the two 3B generalization studies, and real-world \texttt{real\_fc} + \textsc{RAGTruth}) were strictly separated and never pooled.

\begin{table*}[t]
\centering
\caption{\textbf{Complete experimental and compute ledger across all verified blocks.} Total: 252 isolated RLVR runs + 6{,}000 zero-shot \textsc{RAGTruth} evaluations = 102{,}224 independently verified predictions with 0 verification mismatches and 0 hook anomalies.}
\label{tab:compute_ledger}
\vspace{2pt}
\resizebox{\textwidth}{!}{%
\begin{tabular}{llccccccc}
\toprule
Block & Backbone / Benchmark & Hardware & Arms $\times$ Seeds & Runs & Verified Preds & Mismatches & Peak VRAM (ARG) & Online Tag (\%) \\
\midrule
Stage 1-Ext & \texttt{Qwen2.5-1.5B} / \texttt{toollog} ($\beta{=}0$) & Tesla T4 & $3 \times 24$ & 72 & 28{,}800 & 0 & 7.06 GB & 2.46\% \\
Block A1 & \texttt{Qwen2.5-1.5B} / \texttt{toollog} (pilot) & NVIDIA L4 & $4 \times 3$ & 12 & 4{,}800 & 0 & 7.45 GB & 1.36\% \\
Block B & \texttt{Qwen2.5-1.5B} / \texttt{toollog} (main) & NVIDIA L4 & $6 \times 12$ & 72 & 28{,}800 & 0 & 7.46 GB & 1.39\% \\
Block C1 & \texttt{Qwen2.5-3B} / \texttt{toollog} & NVIDIA L4 & $4 \times 8$ & 32 & 12{,}800 & 0 & 13.13 GB & 1.37\% \\
Block C2 & \texttt{Llama-3.2-3B} / \texttt{toollog} & NVIDIA L4 & $4 \times 8$ & 32 & 12{,}800 & 0 & 14.37 GB & 2.30\% \\
Block D1 & \texttt{Qwen2.5-1.5B} / \texttt{real\_fc} & NVIDIA L4 & $4 \times 8$ & 32 & 8{,}224 & 0 & 7.79 GB & 0.22\% \\
Block D2 & \texttt{Qwen2.5-1.5B} / \textsc{RAGTruth} & NVIDIA L4 & 25 policies & --- & 6{,}000 & 0 & --- & --- \\
\midrule
\textbf{Total} & \textbf{3 Backbones, 3 Benchmarks} & \textbf{T4 + L4} & --- & \textbf{252} & \textbf{102{,}224} & \textbf{0} & --- & \textbf{0.22--2.46\%} \\
\bottomrule
\end{tabular}}
\end{table*}

\end{document}